\documentclass[10pt,twocolumn,letterpaper]{article}
\newif\ifwithsupp \withsupptrue 
\usepackage[pagenumbers]{cvpr}
\usepackage{microtype}

\usepackage{amsmath,amssymb,booktabs,tabularx}
\usepackage{tikz}
\usepackage{float}
\usetikzlibrary{arrows.meta,positioning}

\definecolor{tmDINO}{HTML}{0072B2}\definecolor{tmDA}{HTML}{D55E00}\definecolor{tmVGGT}{HTML}{009E73}\definecolor{tmDIY}{HTML}{CC79A7}\definecolor{tmSIG}{HTML}{444444}
\newcommand{\tmDINO}{{\scriptsize\color{tmDINO}$\bullet$}}
\newcommand{\tmDA}{{\scriptsize\color{tmDA}$\blacksquare$}}
\newcommand{\tmVGGT}{{\scriptsize\color{tmVGGT}$\blacklozenge$}}
\newcommand{\tmDIY}{{\scriptsize\color{tmDIY}$\blacktriangle$}}
\newcommand{\tmSIG}{{\scriptsize\color{tmSIG}$\blacktriangledown$}}
\usepackage{colortbl}
\definecolor{oursbg}{gray}{0.92}
\newcommand{\oursrow}[1]{\rowcolor{oursbg}\multicolumn{1}{@{}>{\columncolor{oursbg}[0pt][\tabcolsep]}l}{#1}}
\newcommand{\oursrowend}{\multicolumn{1}{>{\columncolor{oursbg}[.16667em][0pt]}l@{}}{}}
\newcommand{\oursrowlast}[1]{\multicolumn{1}{>{\columncolor{oursbg}[\tabcolsep][0pt]}r@{}}{#1}}
\definecolor{gaincolor}{gray}{0.35}
\definecolor{losscolor}{RGB}{150,150,150}
\newcommand{\gain}[1]{\,{\scriptsize\textcolor{gaincolor}{#1}}}

\newcommand{\dz}{d_z}

\newcommand{\ourMethod}{FeatMode\xspace}
\definecolor{cvprblue}{rgb}{0.21,0.49,0.74}
\usepackage[pagebackref,breaklinks,colorlinks,allcolors=cvprblue]{hyperref}
\hypersetup{pdftitle={FeatMode: Conditional Distillation of Visual Representations},pdfauthor={Olaf D\"unkel, Nikita Araslanov, Christian Theobalt, Christian Rupprecht, Adam Kortylewski}}
\newcommand{\projectpage}{https://genintel.github.io/FeatMode/}
\def\confName{CVPR}
\def\confYear{2027}
\title{FeatMode: Conditional Distillation of Visual Representations}
\author{Olaf D\"unkel$^{1}$ \quad Nikita Araslanov$^{2}$ \quad Christian Theobalt$^{1}$\\
Christian Rupprecht$^{2}$ \quad Adam Kortylewski$^{3}$\\[2pt]
$^{1}$Max Planck Institute for Informatics, Saarland Informatics Campus\\
$^{2}$University of Oxford \quad $^{3}$University of Freiburg\\[2pt]
{\small\url{\projectpage}}}
\begin{document}
\maketitle
\raggedbottom
\begin{abstract}
No single frozen encoder is best for every task: encoders trained with different objectives excel on different downstream tasks. Multi-teacher distillation compresses several such teachers into one student, but it has to trade off their disagreements once, during distillation, and commits to a single fixed representation before the downstream task is known. We propose teacher-conditioned distillation, which avoids this early commitment: the student is conditioned on a compact mode embedding and is trained to reproduce a different teacher for each embedding, so that one model provides a family of representations. Our method, \ourMethod, implements the conditioning with a feature aggregator that combines the intermediate layers of a frozen pretrained backbone. 
Each teacher corresponds to a mode of the conditional representation, and its mode embedding recovers this mode. With the mode embedding optimized per task, \ourMethod approaches the best teacher on semantic segmentation, depth and surface normal estimation, and correspondence finding, whereas each teacher is strong only on some of these tasks. Compared with a student with fixed distillation from the same teachers, \ourMethod reproduces each teacher more faithfully and transfers better to downstream tasks.
\end{abstract}

\section{Introduction}

\begin{figure}[t]
\centering
\includegraphics[width=\columnwidth]{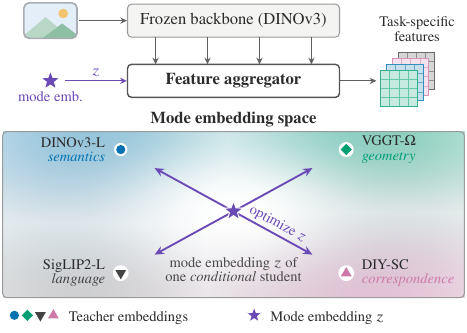}
\caption{\textbf{One conditional student contains complementary representations.} \ourMethod is a feature aggregator on a frozen backbone, and its mode embedding selects representations from teachers whose performances vary across downstream tasks.}
\label{fig:teaser}
\vspace{-5pt}
\end{figure}

\begin{figure}[t]
\centering
\includegraphics[width=\columnwidth]{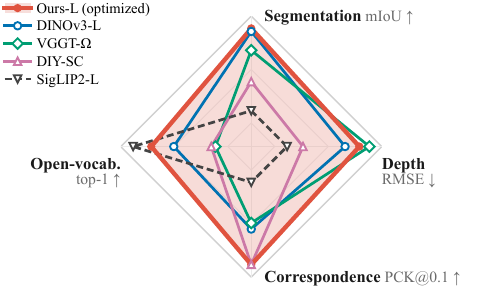}
\caption{\textbf{\ourMethod captures complementary teacher representations.}
No single teacher is best on all tasks. With the mode embedding optimized per task, \ourMethod approaches the best teacher on most tasks. Each axis is min-max normalized over the shown models, and outward is better on every axis. Segmentation is evaluated on ADE20K, depth on NYUv2, correspondence on SPair-71k and open-vocabulary classification on ImageNet-1k.
}
\label{fig:steering_radar}
\vspace{-5pt}
\end{figure}

Pretrained vision encoders~\citep{clip,siglip,mae,dino,dinov2,dinov3} are considered highly reusable.
A single backbone can accommodate many tasks through lightweight task-specific heads.
However, this reusability rests on the implicit assumption that the encoder provides an optimal representation for each task.
This assumption poses several practical challenges. 
First, different layers in a pretrained vision encoder can favor different tasks \cite{Walmer:2023:TMI,perception_encoder,mol}.
This implies the need to identify a task-optimal layer in a vision encoder for each downstream task.
Second, feature properties in vision encoders depend on the pretraining strategy~\citep{perception_encoder,sak,ver,goldblum_battle,probe3d,lexicon3d}, as \cref{fig:steering_radar} illustrates.
For example, CLIP and SigLIP2 \cite{clip,siglip,siglip2}, trained with image-text supervision, transfer well to open-vocabulary and retrieval tasks.
Masked prediction~\cite{beit,mae,ibot} and self-distillation~\cite{dino,ibot,dinov2,dinov3} can provide dense features with good semantic localization.
Geometric~\cite{croco,dust3r,depth_anything_v2,vggt,vggt_omega} and matching-based objectives~\cite{geoaware_sc,diysc} can specialize features for geometry and correspondence tasks.
Given this specialization across models and layers, it is often unclear which pretrained representation will work best for a given downstream task. How can we obtain representations tailored to individual downstream tasks without knowing this beforehand?

One approach is multi-teacher distillation, such as AM-RADIO, its successors and UNIC~\citep{am_radio,radio25,unic}.
These works train a student network to reconstruct the heterogeneous representations of multiple teacher networks.
The resulting students exhibit strong downstream performance, sometimes even surpassing that of their teachers~\citep{am_radio}.
However, such a student emits a single representation of fixed size. Where the teachers encode complementary information, the student has to trade them off, and it does so once, during distillation, for every later task.
A student can therefore be strong overall and still not retain what makes each teacher the best choice for its task: in our controlled comparison, a student with fixed distillation reproduces each teacher less faithfully than its conditional counterpart.

In contrast to classical multi-teacher distillation, we aim to preserve the complementarity of the teacher representations.
Concretely, we train a \emph{conditional} student model that holds one representation mode per teacher and keeps them accessible at inference time.
We implement this by jointly learning a compact mode embedding per teacher, used to condition the student model.
At test time, the mode embedding can be optimized based on downstream objectives, allowing the student to select the representation that is most useful for the downstream task, as indicated in \cref{fig:teaser}.
We refer to this as \emph{teacher-conditioned distillation}.
The student still distills the teachers into shared weights, but no longer has to reconcile them in one output representation.

Teacher-conditioned distillation requires a mechanism to condition the output representation on the mode embedding.
Following previous observations of feature diversity across model layers~\cite{perception_encoder}, we design a conditional transformer-based feature aggregator on top of a frozen pretrained backbone~\citep{dinov3}.
Unlike conditioning inside the backbone, with visual prompts~\citep{vpt} or gated cross-attention~\citep{steervit}, the aggregator reads several backbone layers directly, so the conditional output can draw on several levels of abstraction. The backbone stays untouched: its features are computed once per image, and changing the mode embedding for another task only re-runs the aggregator.

Conditioned per task, a single \ourMethod model approaches the best teacher on semantic segmentation, depth and surface normal estimation, and semantic and geometric correspondence, whereas each teacher is strong only on some of these tasks (\cref{fig:steering_radar,tab:main_comparison}). The conditioning is not limited to the patch features: the global feature is conditioned as well, and with the mode embedding of SigLIP2 it supports open-vocabulary classification. Optimizing the mode embedding on a downstream task provides an effective strategy for specializing the representation to the task, even from few labeled examples, and does not require knowing which teacher suits the task.

To summarize, our contributions are the following:
\begin{itemize}
\setlength{\itemsep}{1pt}
\setlength{\parskip}{0pt}
\item We introduce \ourMethod, a teacher-conditioned distillation framework that distills several complementary teachers into one conditional aggregator that combines intermediate layers of a frozen pretrained backbone. A mode embedding controls which representation the output reproduces at inference time.
\item We show that this produces a conditional representation that keeps complementary teacher properties available (\cref{fig:steering_radar,tab:main_comparison}).
\item In controlled experiments with the same architecture and teachers, a conditional student reproduces the teachers more faithfully and performs better downstream than a student with fixed distillation (\cref{sec:exp_unsteered}).
\end{itemize}

\section{Related Work}
\begin{figure*}[t]
\centering
\includegraphics{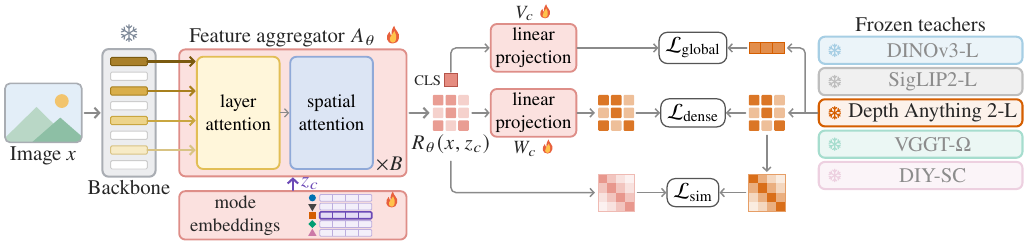}
\caption{\textbf{Teacher-conditioned distillation.} A feature aggregator on top of a frozen backbone combines several backbone layers into the representation $R_\theta(x,z_c)$, conditioned on the mode embedding $z_c$ of a teacher~$c$. Each teacher has its own mode embedding. With the embedding of one teacher (here Depth Anything 2-L), linear projections of the representation ($W_c$ for the dense and $V_c$ for the global features) are trained to reproduce the dense and global features of this teacher, and the similarity structure between patches is matched to that of the teacher.}
\label{fig:method}
\vspace{-10pt}
\end{figure*}
\noindent\textbf{Multi-teacher distillation.} Knowledge distillation transfers the knowledge of an ensemble or a larger model into a single model~\citep{hinton_distillation,fitnets}. Classic multi-teacher distillation combines teachers that share a label space~\citep{asif_ensemble_kd}, and knowledge amalgamation merges heterogeneous teachers into one student~\citep{shen_amalgamating,ye_student_master,shen_customizing}. Agglomerative models apply distillation to heterogeneous vision foundation models and train one encoder with a head per teacher~\citep{am_radio,radio25,cradiov4,sam_clip,unic,theia,dune,siglino,graft}. EUPE~\citep{eupe} distills such a model further into an efficient encoder, and related work transfers complementary knowledge between arbitrary pretrained models~\citep{roth_fantastic_gains}. The result is a static representation~\citep{ver}. Differences in the feature distributions of the teachers are balanced by normalization~\citep{phi_s}, and a student whose features switch between teacher-like modes depending on the input resolution is treated as a defect~\citep{radio25,cradiov4}. Recent works argue that one shared representation is a compromise in which semantic and geometric features interfere~\citep{prism}. Routing-based approaches such as SAK~\citep{sak}, VER~\citep{ver} and PRISM~\citep{prism} therefore add teacher-specific adapters or teacher-conditioned routing over a pool of experts inside the student, and adapt to downstream tasks with task supervision, while OMNI~\citep{omni_pathology} keeps one token per teacher and combines the resulting global features. Others keep several encoders at inference~\citep{eagle,brave,orchestrate_vfm}. We share the premise but keep one model and condition its representation on a continuous, low-dimensional mode embedding, so that a single model produces different representations instead of one compromise. Unlike multi-task learning~\citep{caruana_mtl,vandenhende_mtl_survey,xu_mtl_kd}, our distillation uses no task objective, and this embedding is optimized for a downstream task.

\noindent\textbf{Conditioned representations.} Conditioning a network on an external variable~\citep{film,hypernetworks} lets one model represent a family of functions, \eg a continuum of trade-offs in the training objective~\citep{yoto,pareto_hypernetworks} or several supervised tasks~\citep{maninis_attentive,sun_task_switching}, between which the user chooses. Amortized invariance learning fits a vector of augmentation invariances downstream~\citep{hyperinvariances,amortised_invariance}, FLUTE fits the FiLM parameters of a universal template to few-shot tasks~\citep{flute}, and quality-diversity learning lets each task select among diverse features~\citep{quality_diversity}. SteerViT~\citep{steervit} steers a frozen ViT with text, and conditional representation learning~\citep{conditional_repr} projects features onto a text-defined basis for a user criterion. Both select what is represented rather than which kind of representation, while steerable filters and CNNs~\citep{freeman_steerable,cohen_steerable_cnns} vary features along known geometric transformations. Our mode embedding instead conditions the representation on complementary teachers, and the teacher embeddings are learned during distillation without task labels.

\noindent\textbf{Adapting frozen representations.} The layer of a frozen backbone that suits a task best depends on the task~\citep{elmo,perception_encoder}, which motivates readouts over several layers~\citep{hypercolumns,dpt,ladder_side_tuning,vqt,mmdiff,mol}. Alternatively, a small set of new parameters adapts the backbone~\citep{adapters,lora,vpt}. Both are typically optimized separately for each downstream task. Meta-learning learns a low-dimensional space in which new tasks are solved~\citep{leo,cavia}, but needs labels from various tasks. Our aggregator is a multi-layer readout that is trained once, by distillation, and the mode embedding provides such a space without labels.

\noindent\textbf{Combining models in weight space.} Models fine-tuned from shared weights can be averaged~\citep{model_soups} or combined through task vectors~\citep{task_arithmetic}. Task experts can also be found by searching around pretrained weights~\citep{neural_thickets}. These weight-space families require a common architecture, even when different initializations are aligned first~\citep{git_rebasin,zipit}, which heterogeneous teachers do not share. We obtain a family of representations instead, where multiple teachers are distilled into one conditional model and the best representation for a task can be found by optimizing the embedding.

\section{Method}
\label{sec:method}

\paragraph{Preliminaries.}
Multi-teacher distillation trains a student $f_\theta$ to reproduce $K$ frozen teachers~\citep{am_radio,unic,theia}. For an image $x$ with $N$ patch tokens, teacher $k$ provides dense features $T_k(x)\in\mathbb{R}^{N\times d_k}$, and the student matches all of them from one representation through per-teacher heads $h_k$ (\eg a linear projection or an MLP):
\begin{equation}
\min_{\theta,\{h_k\}}\;\mathbb{E}_{x} \bigg[ \sum_{k=1}^{K}\ell\big(h_k \circ f_\theta(x),\,T_k(x)\big)\bigg],
\label{eq:fixed}
\end{equation}
with the distillation objective $\ell(\cdot, \:\cdot)$.
Note that the distilled representation $f_\theta(x)$ does not depend on $k$.
Therefore, the student must encode all the information contained in the teachers into the same fixed-dimensional representation $f_\theta(x)$.
When the teachers provide complementary information exceeding the student's capacity, some information must be discarded.
Crucially, the student must make this trade-off without knowledge of the requirements of individual downstream tasks.
\ourMethod is designed to address this limitation.

\subsection{Distilling into a Conditional Representation}
\label{sec:formulation}

\Cref{fig:method} illustrates our framework. 
While distilling several frozen teachers into one student, \ourMethod modulates the output representation based on a compact mode embedding $z \in \mathbb{R}^{d_z}$.
Specifically, each teacher $c$ has a learned mode embedding $z_c$, and setting $z$ to $z_c$ yields the mode of the representation that approximates this teacher. 
After distillation, the mode embedding $z$ can also be optimized for a downstream task to produce a suitable representation for the respective task.

In more detail, teacher-conditioned distillation makes the representation a function of its target.
Each teacher $c$ has a learnable mode embedding $z_c\in\mathbb{R}^{\dz}$. The student is conditioned on a mode embedding $z$:
\begin{equation}
R_\theta(x,z)=A_\theta(H(x),z).
\label{eq:student}
\end{equation}
Here, $H(x)$ denotes intermediate features of a frozen backbone and $A_\theta$ is the feature aggregator, detailed in \cref{sec:aggregator}. The teacher targets are defined in \cref{sec:objective}. The objective keeps the form of \cref{eq:fixed}, but the representation now changes with the target:
\begin{equation}
\min_{\theta,\{z_c\},\{h_c\}}\;\mathbb{E}_{x,c}\;\bigg[\ell\big(h_c \circ R_\theta(x,z_c),\,y_c(x)\big)\bigg],
\label{eq:steerable}
\end{equation}
where $y_c(x)$ is the target of teacher $c$ and $h_c$ is its head, discarded after distillation.
We use a linear projection $h_c(r)=W_c\,r$, encouraging teacher features to be linearly decodable from our representation~\citep{linear_probes}.

The student still compresses the teachers into shared weights, but our formulation does not require it to reconcile them in a single output representation.
Instead, it provides a \textit{conditional} representation through a compact mode embedding.
The conditioning $z$ can adjust the representation to the respective downstream task, as we elaborate in \cref{sec:task_adaptation}.
Conversely, holding $z$ constant throughout training corresponds to the classical multi-teacher formulation (\cf \cref{eq:fixed}), which we use as the baseline and refer to as fixed distillation. We call the resulting student the \emph{fixed} student. Its embedding can still be optimized downstream, but it was not trained to represent different teachers.

Note that selecting a per-task head $h_k$ is not equivalent to conditioning the representation.
The head acts after the shared representation and can only re-read what $f_\theta(x)$ already encodes, whereas $z$ conditions the student and changes the representation itself.

\subsection{Conditional Feature Aggregator}
\label{sec:aggregator}
\begin{figure}[t]
\centering
\includegraphics{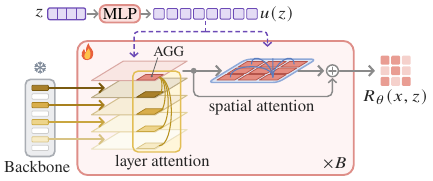}
\caption{\textbf{Feature aggregator.} Through a learned aggregation token (AGG), layer attention combines the features of four frozen backbone layers at every position into one aggregated map, which spatial attention then mixes across positions. The mode embedding $z$ conditions the blocks through cross-attention, and the blocks are repeated $B$ times to produce the representation $R_\theta(x,z)$.}
\label{fig:aggregator}
\vspace{-10pt}
\end{figure}

We implement the conditioning with a feature aggregator operating over the frozen representation of a pretrained vision foundation model (\eg DINOv3~\citep{dinov3}), as shown in \cref{fig:aggregator}. %
The intermediate layers of a pretrained backbone already hold features at several levels of abstraction~\citep{perception_encoder,radio25}.
Therefore, the conditional feature aggregator can recombine the available features.
Specifically, the aggregator reads $L=4$ intermediate layers, $H(x)=(H_1,\dots,H_L)$ with $H_l\in\mathbb{R}^{N\times d}$, and outputs $R_\theta(x,z)\in\mathbb{R}^{N\times D}$ with $D=1024$. The backbone CLS token passes through the aggregator along with the patch tokens and yields the global representation $\bar{R}_\theta(x,z)$.

\paragraph{Architecture.} The aggregator is inspired by the feature aggregation of MMDiff~\citep{mmdiff}, which aggregates features per position with a transformer and refines them with a CBAM~\citep{cbam}. We integrate attention across positions and the conditioning on $z$. Each layer is projected to width $D$, which gives $L$ layer tokens per position. 
We alternate two types of transformer blocks.
A \emph{layer block} applies self-attention along the layer axis, separately at every position, and a learned aggregation token (AGG) collects the layers into one token per position.
A \emph{spatial block} applies self-attention across positions to these aggregated tokens, and its output is fed back into the layer tokens.
The pair of a layer and a spatial block is repeated $B=2$ times.
Attending along one axis at a time avoids attention over all $L\cdot N$ tokens.

\paragraph{Conditioning.} An MLP expands $z$ into eight conditioning tokens $u(z)\in\mathbb{R}^{8\times D}$, read by every block with cross-attention.
With tokens $t$, a block computes
\begin{equation}
\thickmuskip=3mu
t\leftarrow t+\mathrm{SA}(t),\, t\leftarrow t+\mathrm{CA}\big(t,u(z)\big),\, t\leftarrow t+\mathrm{FFN}(t),
\label{eq:block}
\end{equation}
where $\mathrm{SA}$ is self-attention along the axis of the block, $\mathrm{CA}$ is cross-attention with $t$ as queries and $u(z)$ as keys and values. The same $z$ conditions all tokens in an image.

\subsection{Distillation Objective}
\label{sec:objective}
We first resize the dense features of each teacher to the student's token grid and normalize them with PHI-S~\citep{phi_s}, which rotates and rescales a teacher's channels to unit variance, so that no teacher dominates a regression loss. This yields the target $y_c(x)\in\mathbb{R}^{N\times d_c}$ of teacher $c$ over the $N$ patch tokens.

\begin{table*}[t]
\centering\footnotesize\setlength{\tabcolsep}{5pt}
\begin{tabularx}{\textwidth}{@{}Xrrrrrrr@{\,}l@{}}
\toprule
 & & Semantics & \multicolumn{2}{c}{Geometry} & \multicolumn{2}{c}{Correspondence} & \multicolumn{2}{c}{Language}\\
\cmidrule(lr){3-3}\cmidrule(lr){4-5}\cmidrule(lr){6-7}\cmidrule(l){8-9}
Representation & Params & ADE & Depth & Normals & SPair & NAVI & IN-1k\\
 & & mIoU $\uparrow$ & RMSE $\downarrow$ & RMSE$^\circ$ $\downarrow$ & PCK@0.1 $\uparrow$ & @2cm $\uparrow$ & top-1 $\uparrow$\\
\midrule
\multicolumn{9}{@{}l}{\textit{ViT-B}}\\
DINOv2-B w.\ reg.~\citep{dinov2,registers} & 86M & 46.58 & 0.421 & 30.74 & 54.84 & 54.62 & 70.25\\
DINOv3-B~\citep{dinov3} & 86M & \textbf{49.19} & 0.382 & 29.84 & 50.71 & 56.05 & 64.85\\
DIY-SC~\citep{diysc}~\tmDIY & 87M & 44.54 & 0.469 & 33.66 & \textbf{69.76} & \textbf{57.24} & 67.34\\
\addlinespace
RADIOv2.5-B~\citep{radio25} & 98M & 47.62 & 0.393 & 32.03 & 46.90 & 53.87 & 69.69 & {\scriptsize\textcolor{gray}{(68.89)}}\\
C-RADIOv3-B~\citep{radio25,cradiov4} & 98M & 46.89 & 0.378 & 30.88 & 46.52 & 53.07 & 68.02 & {\scriptsize\textcolor{gray}{(71.30)}}\\
\addlinespace
\textit{Best teacher} & & \tmDINO\,52.12 & \tmVGGT\,0.292 & \tmVGGT\,25.30 & \tmDIY\,69.76 & \tmDINO\,61.54 & \tmSIG\,81.72 & \\
\oursrow{\textbf{Ours-B} (DINOv3-B\,$\leftarrow$\,\tmDINO\tmSIG\tmDA\tmVGGT\tmDIY)} & 86M\,+\,55M & & & & & & & \oursrowend\\
\oursrow{\quad best-teacher embedding} & & \tmDINO\,49.02 & \tmVGGT\,\underline{0.364} & \tmVGGT\,\underline{27.20} & \tmDIY\,67.38 & \tmDINO\,55.81 & \tmSIG\,\underline{75.44} & \oursrowend\\
\oursrow{\quad optimized embedding} & & \underline{49.15} & \textbf{0.361} & \textbf{27.19} & \underline{67.59} & \underline{56.24} & \textbf{75.89} & \oursrowend\\
\midrule
\multicolumn{9}{@{}l}{\textit{ViT-L}}\\
DINOv2-L w.\ reg.~\citep{dinov2,registers} & 300M & 47.10 & 0.401 & 32.94 & 54.02 & 57.55 & 72.86\\
DINOv3-L~\citep{dinov3}~\tmDINO & 300M & 52.12 & 0.357 & 29.23 & 54.28 & \textbf{61.54} & 74.23\\
SigLIP2-L~\citep{siglip2}~\tmSIG & 303M & 40.15 & 0.511 & 38.55 & 33.81 & 41.04 & \textbf{81.72} & {\scriptsize\textcolor{gray}{(82.50)}}\\
Depth Anything 2-L~\citep{depth_anything_v2}~\tmDA & 300M & 48.20 & 0.348 & 28.44 & 53.70 & 54.47 & 67.52\\
VGGT-$\Omega$~\citep{vggt_omega}~\tmVGGT & 300M & 49.28 & \textbf{0.292} & \textbf{25.30} & 51.61 & 54.57 & 66.57\\
\addlinespace
RADIOv2.5-L~\citep{radio25} & 320M & 50.44 & 0.366 & 31.28 & 50.79 & 56.87 & 77.94 & {\scriptsize\textcolor{gray}{(78.22)}}\\
C-RADIOv3-L~\citep{radio25,cradiov4} & 320M & 49.54 & 0.364 & 31.65 & 52.39 & 56.99 & 77.94 & {\scriptsize\textcolor{gray}{(79.95)}}\\
\addlinespace
\textit{Best teacher} & & \tmDINO\,52.12 & \tmVGGT\,0.292 & \tmVGGT\,25.30 & \tmDIY\,69.76 & \tmDINO\,61.54 & \tmSIG\,81.72 & \\
\oursrow{\textbf{Ours-L} (DINOv3-L\,$\leftarrow$\,\tmDINO\tmSIG\tmDA\tmVGGT\tmDIY)} & 300M\,+\,56M & & & & & & & \oursrowend\\
\oursrow{\quad best-teacher embedding} & & \tmDINO\,\underline{52.44} & \tmVGGT\,\underline{0.316} & \tmVGGT\,25.65 & \tmDIY\,\underline{69.74} & \tmDINO\,60.18 & \tmSIG\,78.37 & \oursrowend\\
\oursrow{\quad optimized embedding} & & \textbf{52.58} & 0.318 & \underline{25.48} & \textbf{69.88} & \underline{60.27} & \underline{78.38} & \oursrowend\\
\bottomrule
\end{tabularx}
\caption{\textbf{Linear probing across tasks.}
    Frozen representations are evaluated with a linear probe, or head-free for SPair-71k and NAVI.
    \ourMethod is shown with the embedding of the best teacher per task and with the optimized embedding. Ours is labeled with its frozen backbone and the teachers distilled into it (backbone $\leftarrow$ teachers).
    Markers name the teacher whose embedding is used.
    The number of parameters of Ours consists of the parameter count for the frozen backbone and the aggregator.
    Open-vocabulary classification uses a linear map into the SigLIP2 space for all models. Values in parentheses are published results with the model's own text head.
    The derived row \emph{Best teacher} gives per column the best value among the five teachers.
    \textbf{Best} and \underline{second best} per model size, excluding the best-teacher rows.
    }
\label{tab:main_comparison}
\vspace{-10pt}
\end{table*}

For each image, we sample one teacher $c$ and compute the loss on its target only. A linear map $W_c\in\mathbb{R}^{d_c\times D}$ predicts the teacher features from the representation. The dense loss is the mean squared error over tokens and channels,
\begin{equation}
\mathcal{L}_{\mathrm{dense}}=\frac{1}{N\,d_c}\,\big\lVert R_\theta(x,z_c)\,W_c^\top-y_c(x)\big\rVert_F^2,
\label{eq:dense}
\end{equation}
with $W_c$ applied to every token.

A per-token regression does not explicitly constrain the spatial relationships between tokens in an image. 
This spatial structure varies across teachers: for example, features for geometry or matching require a different spatial structure than semantic features.
Therefore, a second objective matches the similarity structure of the patch tokens~\citep{dinov3,perception_encoder}. Let $C(y)\in\mathbb{R}^{N\times N}$ hold the cosine similarities between all pairs of tokens of a feature map $y$. We compare the maps of the representation and the target:
\begin{equation}
\mathcal{L}_{\mathrm{sim}}=\frac{1}{N^2}\,\big\lVert C\big(R_\theta(x,z_c)\big)-C\big(y_c(x)\big)\big\rVert_F^2.
\label{eq:sim}
\end{equation}

We supervise the student's CLS token $\bar{R}_\theta(x,z_c)$ with the global feature $s_c(x)$ of teacher $c$ as target.
A separate linear map $V_c$ predicts $s_c(x)$ from it, with a cosine loss~\citep{am_radio}:
\begin{equation}
\mathcal{L}_{\mathrm{global}}=1-\cos\big(V_c\bar{R}_\theta(x,z_c),\,s_c(x)\big).
\label{eq:global}
\end{equation}
The total loss, \ie $\ell$ in \cref{eq:steerable}, is
\begin{equation}
\mathcal{L}=\mathcal{L}_{\mathrm{dense}}+\mathcal{L}_{\mathrm{sim}}+\mathcal{L}_{\mathrm{global}}.
\end{equation}
We jointly train the aggregator, mode embeddings and readouts, while the backbone and teachers stay frozen.

\subsection{Task Adaptation}
\label{sec:task_adaptation}
After distillation, the student provides a conditional representation $R_\theta(\cdot,z)$ that captures complementary teacher features. 
For task adaptation, we freeze the backbone and the aggregator and optimize the mode embedding jointly with a task head $g_\phi$:
\begin{equation}
z^{\star},\phi^{\star}=\operatorname*{arg\,min}_{z,\phi}\;\mathbb{E}_{(x,y)}\bigg[\,\mathcal{L}_{\mathrm{task}}\big(g_\phi \circ R_\theta(x,z),\,y\big)\bigg].
\label{eq:adaptation}
\end{equation}
With a conditional student, a new task adds only $\dz=4$ parameters in addition to the task head.

\section{Experimental Results}

\subsection{Experimental Setup}
\label{sec:exp_setup}
\paragraph{Model and distillation.} 

The feature aggregator of \ourMethod takes four layers of a frozen DINOv3-B or DINOv3-L backbone as input. Both models are distilled from five teachers with complementary strengths: DINOv3-L~\citep{dinov3} for dense semantics, SigLIP2-L~\citep{siglip2} for language alignment, Depth Anything 2-L~\citep{depth_anything_v2} (DA2-L) for monocular depth, VGGT-$\Omega$~\citep{vggt_omega} for 3D geometry, and DIY-SC~\citep{diysc} for semantic correspondence. We distill on ImageNet-1k~\citep{imagenet} for 30k updates, with a batch size of 128 and at a resolution of 256 pixels.

\paragraph{Evaluation.} Backbone and feature aggregator stay frozen in all evaluations. We train a linear head on the patch features for semantic segmentation on ADE20K~\citep{ade20k} and for depth and surface normal estimation on NYUv2~\citep{nyuv2}, following~\citep{soco,dinov3}, and evaluate semantic correspondence head-free on SPair-71k~\citep{spair71k} (PCK@0.1) and geometric correspondence on NAVI~\citep{navi} (3D correspondence recall within 2\,cm), following~\citep{soco,dinov3,probe3d}. For open-vocabulary classification on ImageNet-1k, we map the CLS token linearly into the embedding space of SigLIP2 and classify it by cosine similarity to the text embeddings of the class names~\citep{text_to_concept}. All compared models are evaluated with the same protocol unless marked otherwise. Further details are given in \cref{sec:supp_evaluation}.

\paragraph{Mode embedding at evaluation.} We report \ourMethod with two choices of the mode embedding. The \emph{best-teacher embedding} is the embedding of the teacher that performs best on the task and shows how closely the student reaches this teacher. The \emph{optimized embedding} is learned jointly with the task head (\cref{eq:adaptation}), or alone on labeled training pairs for the head-free correspondence tasks.

\begin{figure}[t]
\centering
\includegraphics[width=\columnwidth]{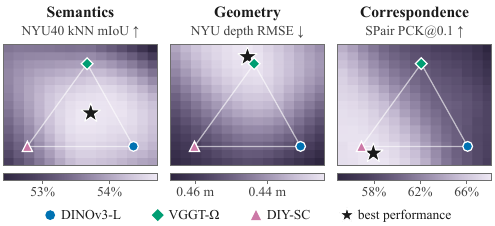}
\caption{\textbf{Different tasks need different representations.} We measure task performance on a $15\times15$ grid over a 2D slice of the mode embedding space through the embeddings of DINOv3-L, DIY-SC and VGGT-$\Omega$, where brighter is better. Markers show the teacher embeddings and the star the best performance. The best-performing region depends on the task. Evaluations use a lightweight protocol: $k$-NN segmentation on the 40-class semantic labels of NYUv2, ridge regression for depth, both on the NYUv2 multi-task subset, and 1k fixed random pairs of SPair-71k.
}
\label{fig:task_landscapes}
\vspace{-5pt}
\end{figure}

\subsection{Evaluating the Conditional Representation}
\label{sec:exp_main}

To test whether \ourMethod captures the representations of complementary teachers, we evaluate it on complementary tasks: semantic segmentation for semantics, depth and normals for geometry, SPair for semantic and NAVI for geometric correspondence, and open-vocabulary classification on ImageNet-1k for language alignment.
\Cref{fig:steering_radar,tab:main_comparison} indicate that \ourMethod can be conditioned on each teacher representation by setting the mode embedding of this teacher.
Consequently, its downstream performance is comparable to that of the best teacher on the respective task.
Specifically, the embedding corresponding to DINOv3-L yields the best performance on semantic segmentation and geometric correspondence, that of DIY-SC on semantic correspondence, that of VGGT-$\Omega$ on depth and normal estimation, and that of SigLIP2-L on open-vocabulary classification.
In each case, the teacher behind the best-performing embedding (\cref{tab:embedding_by_task}) is also the best of the five teachers on that task (\cref{tab:main_comparison}), consistent with each teacher's mode acting as a proxy for its task of expertise.

\begin{figure}[t]
\centering
\includegraphics{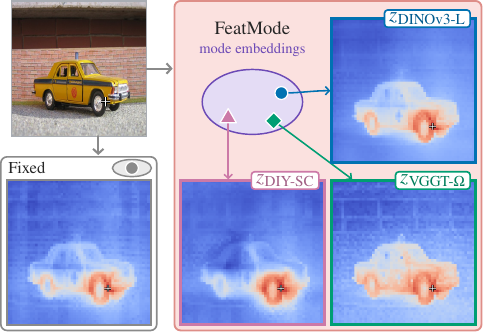}
\caption{\textbf{The conditional representation captures complementary representations.} Cosine feature similarity between the marked patch and all other patches, for Ours-L and the fixed student of the same size. Each map is min-max normalized (blue: low, red: high). While the fixed student commits to one representation, the conditional student captures various representations:
With the DINOv3-L embedding, the features show a smooth semantic structure. With the embedding of DIY-SC, which is trained for semantic correspondence, they localize the corresponding part more sharply. With the VGGT-$\Omega$ embedding, the representation captures more geometric details.
}
\label{fig:steering_cosine}
\vspace{-10pt}
\end{figure}

\paragraph{Conditioning changes the representation.}
\label{sec:exp_space}
\ourMethod captures various complementary representations that can be reached by moving through the embedding space.
\Cref{fig:task_landscapes} shows that different tasks prefer different features, which motivates optimizing a task-specific mode embedding.
Although only the embeddings of the five teachers are learned during distillation, the task performance changes gradually between them, which makes the embedding space optimization-friendly.
Optimizing $z$ moves the mode embedding towards the region of the embedding space that suits the downstream task.
Therefore, one student covers strengths that are otherwise spread over separate models (\textit{optimized embedding} in \cref{tab:main_comparison}), which is useful when the best teacher model is not known beforehand.

\subsection{Conditional versus Fixed Distillation}
\label{sec:exp_unsteered}
For this and the following controlled comparisons (\cref{sec:exp_mechanism,sec:exp_ablations}), we evaluate semantic segmentation, depth estimation, and semantic correspondence, as they capture complementary axes. Teacher-conditioned distillation aims to train a student that holds multiple complementary representations, instead of committing to one. To isolate the effect of the conditioning, we compare \ourMethod with fixed distillation, \ie classical multi-teacher distillation (\cf \cref{eq:fixed}).
The baseline uses the same architecture, teachers, and a single constant mode embedding.
We report how well both students reproduce their teachers and how they perform on downstream tasks in \cref{tab:steering_fit,tab:steering_protocols}.

\begin{table}[t]
\centering\footnotesize\setlength{\tabcolsep}{3pt}
\begin{tabularx}{\columnwidth}{@{}Xrr@{\hspace{8pt}}rr@{\hspace{8pt}}rr@{}}
\toprule
 & \multicolumn{2}{c}{MSE $\downarrow$} & \multicolumn{2}{c}{Cos.\ $\uparrow$} & \multicolumn{2}{c}{$\mathcal{L}_{\mathrm{sim}}$ $\downarrow$}\\
\cmidrule(lr){2-3}\cmidrule(lr){4-5}\cmidrule(l){6-7}
Teacher\hfill Cond. & $\times$ & \checkmark & $\times$ & \checkmark & $\times$ & \checkmark\\
\midrule
DINOv3-L~\tmDINO & 0.306 & \textbf{0.284} & 0.805 & \textbf{0.811} & 0.014 & \textbf{0.005}\\
SigLIP2-L~\tmSIG & 0.658 & \textbf{0.609} & 0.908 & \textbf{0.914} & 0.073 & \textbf{0.029}\\
DA2-L~\tmDA & 0.385 & \textbf{0.364} & 0.800 & \textbf{0.810} & 0.013 & \textbf{0.009}\\
VGGT-$\Omega$~\tmVGGT & 0.268 & \textbf{0.248} & 0.894 & \textbf{0.902} & 0.024 & \textbf{0.006}\\
DIY-SC~\tmDIY & 0.479 & \textbf{0.457} & n/a & n/a & 0.026 & \textbf{0.012}\\
\addlinespace
Mean & 0.419 & \textbf{0.392} & 0.852 & \textbf{0.859} & 0.030 & \textbf{0.012}\\
\bottomrule
\end{tabularx}
\caption{\textbf{Teacher fidelity of conditional and fixed students.}
    MSE of the dense features, cosine similarity of the global feature, and the spatial similarity loss $\mathcal{L}_{\mathrm{sim}}$ capture how well the student trained with fixed distillation ($\times$) and the conditional student (\checkmark) reproduce each teacher on held-out images. The conditional student uses the mode embedding of the respective teacher.
    n/a (not applicable): DIY-SC adds no global feature to its DINOv2-B backbone, so no global target is distilled for it.
    }
\label{tab:steering_fit}
\vspace{0pt}
\end{table}

\begin{table}[t]
\centering\footnotesize\setlength{\tabcolsep}{3pt}
\begin{tabularx}{\columnwidth}{@{}Xcr@{}lr@{}lr@{}l@{}}
\toprule
Optimized downstream & Cond. & \multicolumn{2}{c}{ADE} & \multicolumn{2}{c}{Depth} & \multicolumn{2}{c}{SPair}\\
 & & \multicolumn{2}{c}{mIoU $\uparrow$} & \multicolumn{2}{c}{RMSE $\downarrow$} & \multicolumn{2}{c}{PCK@0.1 $\uparrow$}\\
\midrule
Mode embedding $z$ & $\times$ & 48.71 & & 0.364 & & 62.68 & \\
 & \checkmark & 49.15 & \gain{+0.44} & 0.361 & \gain{$-$0.003} & 67.59 & \gain{+4.91}\\
\addlinespace
Eight tokens & $\times$ & 48.96 & & 0.358 & & 66.90 & \\
 & \checkmark & 49.82 & \gain{+0.86} & 0.352 & \gain{$-$0.006} & 71.64 & \gain{+4.74}\\
\bottomrule
\end{tabularx}
\caption{\textbf{Downstream evaluation of conditional and fixed students.} Downstream, either the 4D mode embedding $z$ or, in place of $z$, the eight conditioning tokens $u(z)$ are optimized directly. Cond.\ marks the conditional student (\checkmark) and the fixed student ($\times$). Conditional distillation consistently improves performance.}
\label{tab:steering_protocols}
\vspace{-10pt}
\end{table}

In contrast to \ourMethod, the fixed student was not trained with teacher-specific mode embeddings, so its representation is not conditioned on the teachers, as the patch cosine similarity maps in \cref{fig:steering_cosine} illustrate.
It has to serve all teachers with a single representation.
As expected, it reproduces the teachers less faithfully than \ourMethod with a teacher-specific mode embedding (\cf \cref{tab:steering_fit}).
On downstream tasks, the baseline's single representation is suboptimal across all tasks in comparison to the conditional student, especially on semantic correspondence (\cref{tab:steering_protocols}). 

\begin{figure}[t]
\centering
\includegraphics{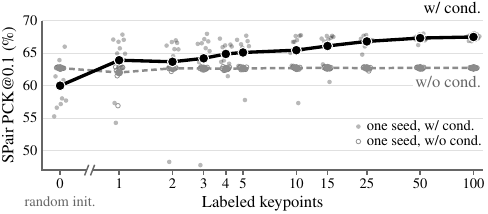}
\vspace{-15pt}
\caption{\textbf{Optimizing the mode embedding from few labeled keypoints.} SPair-71k performance after optimizing the embedding from a random initialization, averaged over ten seeds. While the performance of the fixed student (without conditioning) remains nearly constant, the conditional student (with conditioning) improves with more labeled keypoints.
}
\label{fig:low_sample_steering}
\vspace{-10pt}
\end{figure}

In \cref{fig:low_sample_steering}, we evaluate the conditional representation in a low-sample setting on semantic correspondence (SPair-71k).
Here, the mode embedding is optimized from random initialization on varying numbers of labeled keypoints.
The fixed student learned one representation during distillation, and optimizing its embedding does not result in substantial improvements.
Although it performs better when both students start from a random embedding, a few labeled keypoints suffice to adjust the mode embedding of \ourMethod to a representation that consistently surpasses the baseline.

\subsection{Conditioning Mechanism}
\label{sec:exp_mechanism}
\ourMethod relies on a feature aggregator after the backbone that conditions the output representation on the mode embedding.
An alternative is SteerViT~\citep{steervit}, which conditions inside the frozen backbone: gated cross-attention injected into its blocks implements the feature modulation.
We instead use a feature aggregator after the backbone, so that the backbone features are computed once per image. \Cref{tab:steering_alternatives} presents the teacher fidelity, where SteerViT is trained on the same teachers, data, and schedule, with a similar number of trainable parameters. The feature aggregator reproduces the dense and global teacher features more faithfully, while both mechanisms give a low error for the spatial similarity maps.
The feature aggregator performs slightly worse for semantic segmentation but better for depth and semantic correspondence, which suggests that it captures the correspondence and geometry experts more effectively.

\paragraph{Comparison with routing-based multi-teacher models.}
Recent adaptive multi-teacher distillation methods mainly focus on routing strategies.
We fit only their routing parameters jointly with the task head and compare their performance with \ourMethod in \cref{tab:adjustable_baselines}. Distilled from the teachers of PRISM, \ourMethod is weaker than with its own teachers, in particular on semantic correspondence, where the correspondence teacher DIY-SC is missing, but it still outperforms the other routing-based models.

\begin{table}[t]
\centering\footnotesize\setlength{\tabcolsep}{2pt}
\begin{tabularx}{\columnwidth}{@{}Xrrrrrrr@{}}
\toprule
 & & \multicolumn{3}{c}{Teacher fidelity} & \multicolumn{3}{c}{Downstream}\\
\cmidrule(lr){3-5}\cmidrule(l){6-8}
Conditioning & Params & MSE $\downarrow$ & Cos.\ $\uparrow$ & $\mathcal{L}_{\mathrm{sim}}$ $\downarrow$ & ADE $\uparrow$ & Depth $\downarrow$ & SPair $\uparrow$\\
\midrule
SteerViT~\citep{steervit} & 55M & 0.467 & 0.793 & \textbf{0.011} & \textbf{49.31} & 0.381 & 66.99\\
\oursrow{Ours} & 55M & \textbf{0.392} & \textbf{0.859} & 0.012 & 49.15 & \textbf{0.361} & \oursrowlast{\textbf{67.59}}\\
\bottomrule
\end{tabularx}
\caption{\textbf{Comparison of conditioning mechanisms.}
    We compare conditioning inside the frozen backbone as in SteerViT with conditioning in our aggregator after the backbone, with the same teachers and training. Teacher fidelity is averaged over the teachers.
    }
\label{tab:steering_alternatives}
\vspace{0pt}
\end{table}

\begin{table}[t]
\centering\footnotesize\setlength{\tabcolsep}{4pt}
\begin{tabularx}{\columnwidth}{@{}>{\raggedright\arraybackslash}Xrrrr@{}}
\toprule
Representation & $\Delta P$ & ADE $\uparrow$ & Depth $\downarrow$ & SPair $\uparrow$\\
\midrule
VER~\citep{ver} & 450k & 33.04 & 0.554 & 28.33\\
SAK, task-optimized~\citep{sak} & 4 & 43.82 & 0.463 & 48.90\\
SAK, image-cond. router & 299k & 44.61 & 0.453 & 50.79\\
PRISM, optimized~\citep{prism} & 768 & 42.36 & 0.467 & 42.34\\
\addlinespace
\oursrow{Ours-B, PRISM teachers} & 4 & 48.30 & 0.392 & \oursrowlast{54.81}\\
\oursrow{Ours-B} & 4 & \textbf{49.15} & \textbf{0.361} & \oursrowlast{\textbf{67.59}}\\
\bottomrule
\end{tabularx}
\caption{\textbf{Comparison to routing-based multi-teacher distilled models.} VER, SAK, and PRISM combine adapters or experts inside the student through learned routing. We compare their performance with \ourMethod by fitting their routing parameters on the downstream task objectives with the same evaluation protocol. $\Delta P$ is the parameter count optimized in addition to the task head.}
\label{tab:adjustable_baselines}
\vspace{0pt}
\end{table}

\begin{table}[t]
\centering\scriptsize\setlength{\tabcolsep}{2pt}
\begin{tabularx}{\columnwidth}{@{}Xrrrrrr@{}}
\toprule
 & \multicolumn{3}{c}{Teacher fidelity} & \multicolumn{3}{c}{Downstream}\\
\cmidrule(lr){2-4}\cmidrule(l){5-7}
 & MSE $\downarrow$ & Cos.\ $\uparrow$ & $\mathcal{L}_{\mathrm{sim}}$ $\downarrow$ & ADE $\uparrow$ & Depth $\downarrow$ & SPair $\uparrow$\\
\midrule
\multicolumn{7}{@{}l}{\emph{Distillation targets}}\\
\quad five teachers & 0.393 & 0.860 & 0.031 & 48.93 & 0.363 & 67.63\\
\quad only DINOv3-L layers & n/a & n/a & n/a & 48.53 & 0.368 & 57.06\\
\quad without SigLIP2 & n/a & n/a & n/a & 49.13 & 0.360 & 67.77\\
\addlinespace
\multicolumn{7}{@{}l}{\emph{Distillation objective}}\\
\quad dense + global & 0.393 & 0.860 & 0.031 & 48.93 & 0.363 & 67.63\\
\quad global + spatial & n/a & 0.867 & 0.022 & 48.00 & 0.406 & 49.38\\
\quad dense + global + spatial & 0.392 & 0.859 & 0.012 & 49.15 & 0.361 & 67.59\\
\addlinespace
\multicolumn{7}{@{}l}{\emph{Head}}\\
\quad conditional, linear & 0.393 & 0.860 & 0.031 & 48.93 & 0.363 & 67.63\\
\quad fixed, linear & 0.419 & 0.853 & 0.041 & 48.67 & 0.373 & 65.69\\
\quad fixed, MLP & 0.437 & 0.838 & 0.044 & 48.38 & 0.375 & 65.39\\
\bottomrule
    \end{tabularx}
\caption{\textbf{Ablation of design choices.}
    We ablate the distillation targets, the objective and the head. Teacher fidelity is averaged over the teachers. In the \emph{Head} block, conditional and fixed denote the student with and without conditioning. n/a (not applicable): \emph{only DINOv3-L layers} and \emph{without SigLIP2} are distilled from a different teacher set, so fidelity is not comparable, and \emph{global + spatial} has no dense readout and therefore no comparable dense MSE.
    }
\label{tab:ablations}
\vspace{-10pt}
\end{table}
\subsection{Ablations}
\label{sec:exp_ablations}
We present ablations in \cref{tab:ablations}.
For this, we vary the choice of teachers and the distillation objective, and replace the linear output projection of the aggregator of the fixed student with a shared two-layer MLP. The ablations compare to the variant that was distilled with the dense and global objectives from the five teachers. All distillations were performed with the same data and schedule, and downstream results use the optimized embedding.

\paragraph{Effect of complementary teachers.} Replacing the five teachers with mixtures of the intermediate layers of DINOv3-L, the strongest teacher for semantics, keeps semantic segmentation but removes most of the gain in semantic correspondence and degrades depth slightly. Complementary teachers thus add information that the layers of a single model do not provide. Removing SigLIP2, in turn, slightly improves all three dense tasks. The language-aligned teacher contributes little to dense prediction but is the source of the language alignment used for open-vocabulary classification (\cref{tab:main_comparison}). Across all variants, semantic segmentation changes little while correspondence changes most: the backbone already provides the semantics, and the complementary teachers add geometry and correspondence.

\paragraph{Effect of the spatial similarity term.} The dense term carries the content of the teacher features. With the dense term replaced by the spatial similarity term, the student falls below its frozen backbone (\cref{tab:main_comparison}) on all three tasks. The spatial term shapes how the patches of an image relate to each other but this is not sufficient to capture properties needed for downstream task evaluation. 
However, if it is added in addition to the dense term, it brings the spatial structure of the representation much closer to that of the teachers. 
Because $\mathcal{L}_{\mathrm{sim}}$ constrains the pairwise patch similarities of the representation directly, a single fixed representation cannot match the distinct spatial structures of all five teachers at once, whereas a conditional one matches each of them when conditioned on the respective mode embedding.

\paragraph{Effect of an MLP head.} To study whether a larger capacity of the output projection improves performance, we replace the linear output projection of the fixed student with a shared two-layer MLP. This does not improve downstream performance, and the conditional student still performs better, which supports separating the teachers in the representation itself rather than adding capacity to the head.

\section{Discussion and Conclusion}

\paragraph{Limitations.} The distilled student mainly inherits knowledge from its teachers, so its capabilities are bounded by those of the teacher features.
However, the approach itself is not tied to a particular teacher set and can be extended to further teachers.
Furthermore, \ourMethod still trails the strongest specialist on some tasks.
For task optimization, we only optimize one mode embedding per task, which leaves variation within a task unexplored. Predicting the embedding from the input could be interesting where input-dependent features are desired.

\paragraph{Conclusion.} Vision foundation models are usually treated as fixed feature extractors, and conventional multi-teacher distillation inherits this view by consolidating complementary teachers into a single, compromise representation. Our work shows that representation need not be fixed: by conditioning distillation on a mode embedding, a single model retains access to the complementary strengths of its teachers and can be further adapted to a task by optimizing the low-dimensional mode embedding. Our experiments indicate that such a conditional representation captures the feature geometries of its teachers and approaches the performance of the best teacher across semantics, geometry and correspondence. Conditional representations also hold promise beyond the tasks studied here. In vision-language models, the mode embedding could be predicted from the language input, allowing visual features to adapt to the query. In policy learning, the representation used for planning could adapt to the demands of the current scene and task.

\section*{Acknowledgements}
A. K. acknowledges support via his Emmy Noether Research Group funded by the German Research Foundation (DFG) under grant number 468670075. 
N. A. was funded by the Deutsche Forschungsgemeinschaft (DFG, German Research Foundation) -- Project No. 563662485.
C. R. is in part funded by the European Union (ERC, Volute, 101222037). Views and opinions expressed are however those of the author(s) only and do not necessarily reflect those of the European Union or the European Research Council. Neither the European Union nor the granting authority can be held responsible for them.
We also thank the Gauss Centre for Supercomputing (GCS) for granting computing time on JUPITER at the J\"ulich Supercomputing Centre. JUPITER receives joint support from EuroHPC JU and GCS, funded by the European Commission, the Federal Ministry of Research, Technology and Space (BMFTR), and North Rhine-Westphalia's Ministry of Culture and Science.

\makeatletter\@colroom=\@colht \vsize=\@colht\makeatother
\section*{LLM Usage Statement}

In this work, we used Claude (Anthropic) and Codex (\mbox{OpenAI}) to assist with writing and polishing the manuscript, including improving grammar, language clarity, readability, and presentation. We also used both tools to assist with code implementation and debugging, literature search, the preparation of figures and tables, and the analysis and presentation of results. All scientific decisions, including the methodology and the design of the experiments, were made by the authors. All experimental results were produced and verified by the authors. All AI-assisted text was reviewed and revised by the authors. The authors take full responsibility for the final content of the paper, including all scientific claims, methodology, code, experimental results, analysis, and conclusions.

{\small
\bibliographystyle{ieeenat_fullname}
\bibliography{main}
}

\ifwithsupp
\clearpage
\maketitlesupplementary
\appendix
\raggedbottom
\setcounter{table}{0}
\setcounter{figure}{0}
\setcounter{equation}{0}
\renewcommand{\thetable}{S\arabic{table}}
\renewcommand{\thefigure}{S\arabic{figure}}
\renewcommand{\theequation}{S\arabic{equation}}
\renewcommand{\theHtable}{S\arabic{table}}
\renewcommand{\theHfigure}{S\arabic{figure}}
\renewcommand{\theHequation}{S\arabic{equation}}
This supplementary material provides more details on the architecture, the distillation setting, and the evaluation protocols. 
It further reports additional results and shows more qualitative examples.

\section{Implementation Details}
\label{sec:supp_implementation}

\Cref{tab:supp_architecture} provides architecture details of the feature aggregator (\cref{sec:aggregator}). Ours-B and Ours-L share all settings except the backbone layers they read.
\Cref{tab:supp_distillation,tab:supp_teachers} give hyperparameters of the distillation setting (\cref{sec:objective}). 
\begin{table}[H]
\centering\footnotesize\setlength{\tabcolsep}{4pt}
\begin{tabularx}{\columnwidth}{@{}l>{\raggedright\arraybackslash}X@{}}
\toprule
Component & Setting\\
\midrule
Width $D$ & 1024\\
Attention heads & 4\\
Feed-forward layers & ratio 2, ReLU activation\\
Blocks & $B=2$ pairs of a layer and spatial block\\
Used layers & 3, 6, 9, 12 (Ours-B), 6, 12, 18, 24 (Ours-L)\\
Layer inputs & LayerNorm, bias-free linear projection and learned embedding per layer\\
Conditioning tokens $u(z)$ & MLP $4\rightarrow32\rightarrow8\cdot1024$ with GELU\\
Readouts $W_c$, $V_c$ & bias-free linear\\
\bottomrule
\end{tabularx}
\caption{\textbf{Architecture of the feature aggregator.}}
\label{tab:supp_architecture}
\end{table}

\begin{table}[H]
\centering\footnotesize\setlength{\tabcolsep}{4pt}
\begin{tabularx}{\columnwidth}{@{}l>{\raggedright\arraybackslash}X@{}}
\toprule
Config & Value\\
\midrule
Data & ImageNet-1k training set\\
Updates & 30k\\
Batch size & 128\\
Resolution & 256 pixels\\
Augmentation & random resized crop, horizontal flip\\
Optimizer & AdamW\\
Peak learning rate & $3\times10^{-4}$\\
Learning rate schedule & 500 warm-up steps, constant until step 20k, then cosine decay to $10^{-5}$\\
\bottomrule
\end{tabularx}
\caption{\textbf{Details about the distillation setting.}}
\label{tab:supp_distillation}
\end{table}
\begin{table}[H]
\centering\footnotesize\setlength{\tabcolsep}{4pt}
\begin{tabularx}{\columnwidth}{@{}Xccl@{}}
\toprule
Teacher & Input & Dim. & Global target\\
\midrule
DINOv3-L~\tmDINO & 256 & 1024 & CLS token\\
SigLIP2-L~\tmSIG & 256 & 1024 & pooled image embedding\\
DA2-L~\tmDA & 224 & 1024 & CLS token\\
VGGT-$\Omega$~\tmVGGT & 256 & 1024 & CLS token\\
DIY-SC~\tmDIY & 224 & 768 & n/a\\
\bottomrule
\end{tabularx}
\caption{\textbf{Teachers.} Each teacher sees the same crop as the student, at an input resolution that gives a $16\times16$ patch grid. n/a (not applicable): DIY-SC adds no global feature to its DINOv2-B backbone, so no global target is distilled for it.}
\label{tab:supp_teachers}
\end{table}

\section{Evaluation Protocols}
\label{sec:supp_evaluation}

\subsection{Downstream tasks}
\label{sec:supp_tasks}
We mainly follow the protocols of DINOv3, SOCO, and Probe3D~\citep{dinov3,soco,probe3d}. \Cref{tab:supp_protocols} lists the setting of each task.
Heads and the mode embedding are optimized jointly with AdamW.
\begin{table}[t]
\centering\footnotesize\setlength{\tabcolsep}{4pt}
\begin{tabularx}{\columnwidth}{@{}>{\raggedright\arraybackslash}p{2.3cm}l>{\raggedright\arraybackslash}X@{}}
\toprule
Task & Res. & Head\\
\midrule
ADE20K & 448 & linear\\
NYUv2 depth & $416\times544$ & batch norm.\ and linear, 256 bins\\
NYUv2 normals & 512 & linear\\
SPair-71k & 500 & none\\
NAVI & 512 & none\\
Open-vocabulary ImageNet-1k & 256 & linear\\
\bottomrule
\end{tabularx}
\caption{\textbf{Overview of the downstream protocols.}}
\label{tab:supp_protocols}
\end{table}

\paragraph{ADE20K.} The head predicts class scores from the patch features. We evaluate mIoU after the final epoch.

\paragraph{NYUv2 depth.} The head predicts depth bins between 0.001 and 10\,m and is trained with the scale-invariant logarithmic loss. We evaluate RMSE after the final epoch at full resolution with flip augmentation and the Eigen crop.

\paragraph{NYUv2 surface normals.} The head predicts the normal vector and is trained with an angular loss. We evaluate the angular RMSE per image after the final epoch and average it over the test images.

\paragraph{SPair-71k.} The evaluation is head-free. Images are padded to a square, the descriptor of each source keypoint is sampled bilinearly, and the prediction is the location of the highest cosine similarity in the target image. We evaluate PCK@0.1 with respect to the larger side of the target bounding box, averaged over all test keypoints. To fit $z$, we minimize cross-entropy between the cosine-similarity maps of the corresponding keypoints.

\paragraph{NAVI.} The evaluation is head-free. Features of object crops are matched between two views by cosine nearest neighbors. We keep the 1{,}000 matches with the best ratio-test scores and evaluate the fraction with a 3D error below 2\,cm on the 555 wild-set test pairs. To fit $z$, we use the same loss as for SPair-71k on pairs of training scenes.

\paragraph{Open-vocabulary ImageNet-1k.} The head is an affine map from the frozen global feature of each model (\cref{sec:supp_baselines}) to the SigLIP2-L image embedding, fitted by ridge regression without labels on 20{,}000 ImageNet training images. We evaluate top-1 accuracy, classifying by cosine similarity to the SigLIP2-L text embeddings of the class names averaged over 80 prompt templates. To fit $z$, we use the cross-entropy on the training labels (\cref{sec:supp_mode_embedding}).

\paragraph{Teacher fidelity.} We measure the fidelity in \cref{tab:steering_fit,tab:steering_alternatives,tab:ablations} on 1{,}000 random images of the ImageNet validation set. The dense error is the MSE between $R_\theta(x,z_c)\,W_c^\top$ and the PHI-S~\citep{phi_s} normalized teacher features, the global score is the cosine similarity between the global readout and the global feature of the teacher, and the spatial score is $\mathcal{L}_{\mathrm{sim}}$ (\cref{eq:sim}). Each model uses the mode embedding of the respective teacher, and the fixed student uses its constant embedding.

\subsection{Mode embedding at evaluation}
\label{sec:supp_mode_embedding}
The best-teacher embedding is the embedding of the teacher that performs best on the respective task in \cref{tab:main_comparison}. The optimized embedding starts at the embedding of DINOv3-L (SigLIP2-L for open-vocabulary classification), and the fixed student starts from its constant embedding. Except for open-vocabulary classification (below), the mode embedding is optimized jointly with the task head and with AdamW.

\paragraph{Open-vocabulary classification.} The optimized embedding is fitted with a cross-entropy loss on ImageNet training labels. The readout is then fitted again with the embedding fixed. This fitting gives only a small improvement compared to using the fixed SigLIP2-L embedding (\cref{tab:main_comparison,tab:embedding_by_task}).

\paragraph{Eight conditioning tokens.} For the rows of \cref{tab:steering_protocols} that optimize the eight conditioning tokens, we optimize $u(z)\in\mathbb{R}^{8\times1024}$ directly. Training follows the same protocol as for $z$.

\subsection{Details of figures in the main paper}
\label{sec:supp_figure_protocols}
\paragraph{Task landscapes (\cref{fig:task_landscapes}).} We evaluate a $15\times15$ grid on a 2D slice through the embeddings of DINOv3-L, DIY-SC and VGGT-$\Omega$. Depth uses a ridge regression on the 795 training images of NYUv2 at 448 pixels, and semantic segmentation a $k$-nearest-neighbor classifier on the 40-class labels of the same images. SPair-71k is evaluated head-free on 1{,}000 fixed test pairs.

\paragraph{Few labels (\cref{fig:low_sample_steering}).} For each of ten seeds, we draw 1 to 100 labeled keypoints from the training pairs and optimize only $z$. The initialization is drawn from a Gaussian around the mean of the teacher embeddings for the conditional student and around its single learned embedding for the fixed student, with the same noise per seed.

\paragraph{Similarity maps (\cref{fig:steering_cosine}).} Each map shows the cosine similarity between the dense feature at the marked query patch and the features at every patch. The three maps with conditioning use Ours-L with the mode embeddings of DINOv3-L, DIY-SC and VGGT-$\Omega$, and the map without conditioning uses the fixed student of the same size.

\section{Baselines}
\label{sec:supp_baselines}
\begin{table*}[t]
\centering\footnotesize\setlength{\tabcolsep}{4pt}
\begin{tabularx}{\textwidth}{@{}>{\raggedright\arraybackslash}p{3.6cm}>{\raggedright\arraybackslash}p{3.6cm}>{\raggedright\arraybackslash}p{4.6cm}>{\raggedright\arraybackslash}Xr@{}}
\toprule
Model & Student & Teachers & Optimized downstream & $\Delta P$\\
\midrule
VER & ViT-B & DINOv2, ViT, CLIP & three task routers & 450k\\
SAK, task-optimized & ViT-B & DINOv2-B, CLIP-B, SAM-B & four mixture weights & 4\\
SAK, image-cond.\ router & ViT-B & DINOv2-B, CLIP-B, SAM-B & image-conditioned router & 299k\\
PRISM, optimized & ViT-B & DINOv2-L,  SAM-L, CLIP-L & teacher condition & 768\\
\addlinespace
Ours-B, PRISM teachers & DINOv3-B and aggregator & DINOv2-L, SAM-L, CLIP-L & mode embedding & 4\\
\bottomrule
\end{tabularx}
\caption{\textbf{Models with task-optimized parameters.} $\Delta P$: number of parameters optimized downstream besides the task head. Ours-B with the teachers of PRISM uses the aggregator, data, schedule of 30k updates and objective of Ours-B.}
\label{tab:supp_routing}
\end{table*}

\paragraph{Frozen models.} The frozen models of \cref{tab:main_comparison} use their official checkpoints and their own preprocessing. Unless stated otherwise, the dense features are the patch features of the last block after the final normalization, and the global feature used for open-vocabulary classification is the CLS token. For SigLIP2-L, it is the pooled image embedding. For Depth Anything 2-L, we use its DINOv2-L-based encoder without the depth head. For VGGT-$\Omega$, we use its per-frame image encoder without the multi-view aggregator. For DIY-SC, the dense features are the output of its adapter on DINOv2-B, and the global feature is the CLS token of this DINOv2-B. For RADIOv2.5 and C-RADIOv3, the global feature is the concatenation of the summary tokens. The published open-vocabulary results in parentheses are from the SigLIP2 paper~\citep{siglip2}, the RADIOv2.5 technical report and the C-RADIOv4 model card.

\paragraph{SteerViT.} For \cref{tab:steering_alternatives}, we adapt SteerViT~\citep{steervit} to the frozen DINOv3-B, with gated cross-attention in all 12 blocks and 16 attention heads. In place of the text encoder, each teacher has a learned 4-dimensional mode embedding as in \ourMethod, and an MLP ($4\rightarrow32\rightarrow8\cdot768$) maps it to eight conditioning tokens that the image tokens attend to. As for \ourMethod, the final patch and CLS tokens are projected linearly to 1024 dimensions and followed by the per-teacher linear readouts.

\paragraph{Routing-based models.} For \cref{tab:adjustable_baselines}, we use the released checkpoints of VER~\citep{ver}, SAK~\citep{sak} and PRISM~\citep{prism}, keep their backbone and experts frozen, and optimize only their routing parameters jointly with the task head (\cref{tab:supp_routing}), similar to \ourMethod.

\section{Additional Results}
\label{sec:supp_results}

\subsection{All teacher embeddings per task}
\label{sec:supp_embedding_by_task}
\Cref{tab:main_comparison} reports the best-teacher embedding per task. \Cref{tab:embedding_by_task} lists the performance of every teacher embedding. 
\begin{table}[H]
\centering\scriptsize\setlength{\tabcolsep}{2pt}
\begin{tabularx}{\columnwidth}{@{}Xrrrrrr@{}}
\toprule
Mode embedding & ADE & Depth & Normals & SPair & NAVI & IN-1k\\
 & mIoU $\uparrow$ & RMSE $\downarrow$ & RMSE$^\circ$ $\downarrow$ & PCK@0.1 $\uparrow$ & @2cm $\uparrow$ & top-1 $\uparrow$\\
\midrule
\multicolumn{7}{@{}l}{\emph{Ours-B}}\\
\quad DINOv3-L~\tmDINO & \textbf{49.02} & 0.366 & 28.40 & 55.86 & \textbf{55.81} & 75.09\\
\quad SigLIP2-L~\tmSIG & 46.60 & 0.406 & 30.41 & 45.93 & 43.13 & \textbf{75.44}\\
\quad DA2-L~\tmDA & 47.97 & 0.378 & 28.04 & 56.91 & 53.64 & 74.22\\
\quad VGGT-$\Omega$~\tmVGGT & 48.60 & \textbf{0.364} & \textbf{27.20} & 55.56 & 52.90 & 71.94\\
\quad DIY-SC~\tmDIY & 47.89 & 0.390 & 28.51 & \textbf{67.38} & 55.57 & 70.10\\
\midrule
\multicolumn{7}{@{}l}{\emph{Ours-L}}\\
\quad DINOv3-L~\tmDINO & \textbf{52.44} & 0.333 & 27.96 & 54.65 & \textbf{60.18} & 74.84\\
\quad SigLIP2-L~\tmSIG & 49.65 & 0.350 & 29.15 & 46.52 & 45.02 & \textbf{78.37}\\
\quad DA2-L~\tmDA & 50.95 & 0.325 & 26.35 & 58.17 & 56.82 & 76.11\\
\quad VGGT-$\Omega$~\tmVGGT & 51.93 & \textbf{0.316} & \textbf{25.65} & 56.29 & 56.77 & 73.17\\
\quad DIY-SC~\tmDIY & 50.56 & 0.331 & 26.76 & \textbf{69.74} & 59.68 & 75.73\\
\bottomrule
\end{tabularx}
\caption{\textbf{All teacher embeddings per task.} Our models with the mode embedding fixed to the embedding of one teacher. Only the task head is trained. SPair and NAVI are evaluated head-free. IN-1k is open-vocabulary classification.}
\label{tab:embedding_by_task}
\end{table}

\subsection{Ablation variants}
\label{sec:supp_ablation_variants}
\Cref{tab:supp_ablation_variants} defines the variants of \cref{tab:ablations}. All use the architecture, data and schedule of Ours-B. The fidelity entries marked n/a (not applicable) in \cref{tab:ablations} cannot be computed for the respective variant: \emph{only DINOv3-L layers} and \emph{without SigLIP2} are distilled from a different teacher set, so the mean over the five teachers is not defined for them, and \emph{global + spatial} has no dense readout and therefore no comparable dense MSE.
\begin{table}[t]
\centering\footnotesize\setlength{\tabcolsep}{4pt}
\begin{tabularx}{\columnwidth}{@{}>{\raggedright\arraybackslash}p{2.7cm}>{\raggedright\arraybackslash}X@{}}
\toprule
Row of \cref{tab:ablations} & Definition\\
\midrule
five teachers / dense + global / conditional, linear & The reference row: Ours-B distilled without the spatial similarity term\\
only DINOv3-L layers & The five teachers are replaced by the last 12 layers of DINOv3-L\\
without SigLIP2 & Distilled from the remaining four teachers\\
global + spatial & The dense term is dropped, so no dense readout is learned\\
dense + global + spatial & Ours-B\\
fixed, linear & Fixed distillation, Ours-B distilled without the spatial similarity term\\
fixed, MLP & Fixed distillation, and a two-layer MLP of hidden width 1024 with LayerNorm and GELU replaces the linear output projection of the aggregator\\
\bottomrule
\end{tabularx}
\caption{\textbf{Ablation variants.}}
\label{tab:supp_ablation_variants}
\end{table}

\subsection{Distillation seeds}
\label{sec:supp_seeds}
\Cref{tab:supp_seeds} compares conditional and fixed distillation across distillation seeds. With the dense and global objectives (\emph{Head} block of \cref{tab:ablations}), the conditional student is ahead on all three tasks for each of the three seeds, most clearly on semantic correspondence.
\begin{figure*}[tp]
\centering
\includegraphics[width=0.97\textwidth]{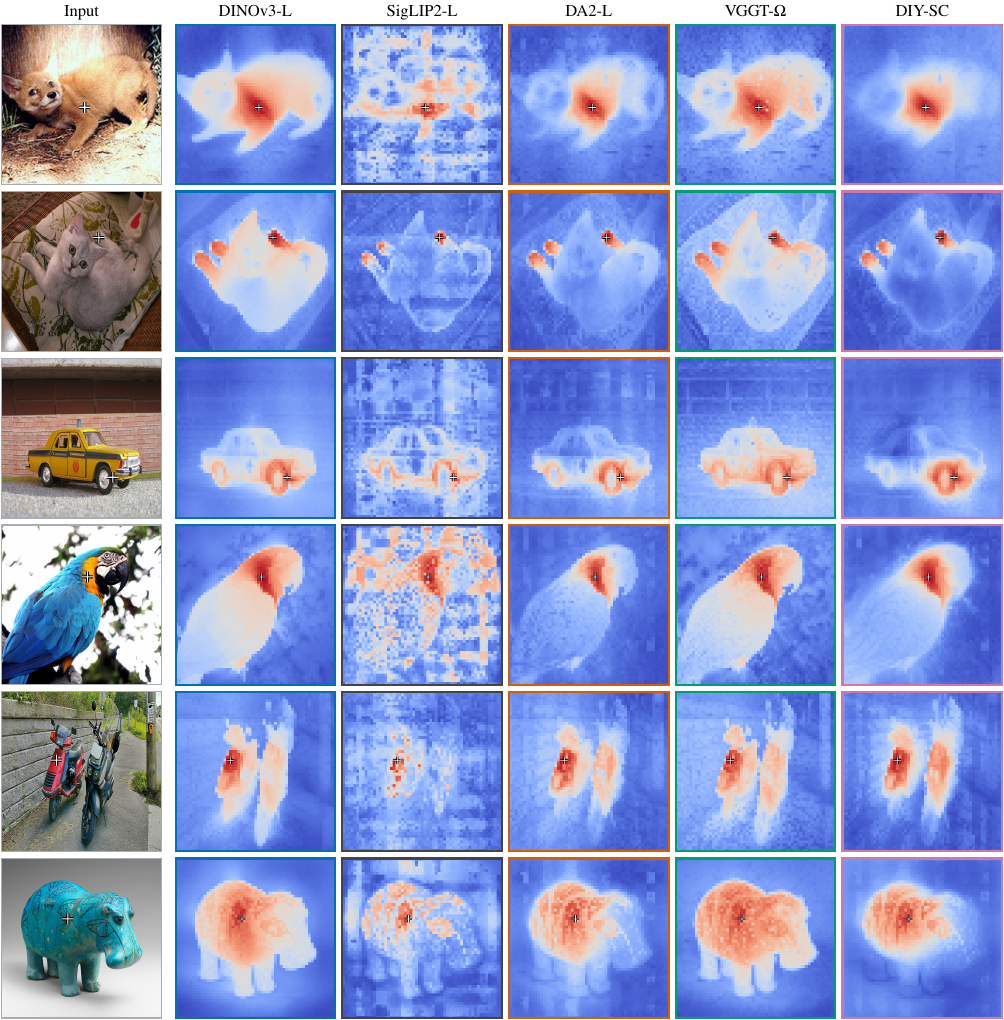}
\caption{\textbf{Cosine similarity maps of Ours-L under the five teacher embeddings.} Cosine similarity between the representation at the query patch (cross) and at every patch. The first row is an ImageNet image, followed by two SPair-71k images and three CC0 photos. The third row is the image of \cref{fig:steering_cosine}. Fennec: ImageNet validation set. Cat and car: SPair-71k~\citep{spair71k}. Hippopotamus figurine: The Metropolitan Museum of Art (CC0). Other photos: CC0, Wikimedia Commons.}
\label{fig:supp_qual_maps}
\end{figure*}
\begin{table}[H]
\centering\footnotesize\setlength{\tabcolsep}{5pt}
\begin{tabularx}{\columnwidth}{@{}Xrrr@{}}
\toprule
 & ADE & Depth & SPair\\
 & mIoU $\uparrow$ & RMSE $\downarrow$ & PCK@0.1 $\uparrow$\\
\midrule
\multicolumn{4}{@{}l}{\emph{Dense + global, conditional $-$ fixed}}\\
\quad seed 0 & +0.26 & $-$0.010 & +1.94\\
\quad seed 1 & +0.20 & $-$0.001 & +2.49\\
\quad seed 2 & +0.41 & $-$0.009 & +2.12\\
\cmidrule{1-4}
\quad mean & +0.29 & $-$0.007 & +2.18\\
\addlinespace
\multicolumn{4}{@{}l}{\emph{Dense + global + spatial, conditional $-$ fixed}}\\
\quad seed 0 & +0.44 & $-$0.003 & +4.91\\
\quad seed 1 & +0.42 & $-$0.003 & +4.82\\
\quad seed 2 & +0.24 & $-$0.008 & +5.09\\
\cmidrule{1-4}
\quad mean & +0.37 & $-$0.005 & +4.94\\
\bottomrule
\end{tabularx}
\caption{\textbf{Distillation seeds.} Difference between the conditional and the fixed student for each distillation seed. Seed 0 gives the models of \cref{tab:ablations,tab:steering_protocols}. }
\label{tab:supp_seeds}
\end{table}

\section{Qualitative Results}
\label{sec:supp_qualitative}
\Cref{fig:supp_qual_maps} shows cosine similarity maps of Ours-L for multiple images conditioned on the five teacher embeddings. With the DINOv3-L embedding, the maps are smooth and tend to cover the whole object, while the DIY-SC embedding concentrates the similarity on the queried part, such as the front wheel of the car. The DA2-L and VGGT-$\Omega$ embeddings give maps that extend over the surface of the object. The SigLIP2-L maps are spatially noisy.

\fi

\end{document}